\documentclass[10pt,twocolumn,letterpaper]{article}

\usepackage[pagenumbers]{cvpr} 

\usepackage{amsmath}
\usepackage{amssymb}
\usepackage{algorithm}
\usepackage{algorithmic}
\usepackage{multirow}
\usepackage{pifont}       
\newtheorem{proposition}{Proposition}
\providecommand{\std}[1]{{\scriptsize$\pm$#1}}
\definecolor{cvprblue}{rgb}{0.21,0.49,0.74}
\usepackage[pagebackref,breaklinks,colorlinks,allcolors=cvprblue]{hyperref}

\def\confName{CVPR}
\def\confYear{2027}

\title{TASK: Scalable Task-Aware Training Set Selection with Kernels}

\author{Youhui Ye\\
Virginia Tech\\
Blacksburg, VA, USA\\
{\tt\small yye1997@vt.edu} 
\and
Liang Shi\\
Virginia Tech\\
Blacksburg, VA, USA\\
{\tt\small sliang@vt.edu}
\and
Lanxin Xiang\\
Virginia Tech\\
Blacksburg, VA, USA\\
{\tt\small francesx@vt.edu}
\and
Xueying Liu\\
Baylor University\\
Waco, TX, USA\\
{\tt\small Xueying\_Liu@baylor.edu}
\and
Feng Guo\\
Virginia Tech\\
Blacksburg, VA, USA\\
{\tt\small feng.guo@vt.edu}
}

\author{
Youhui Ye$^{1}$\thanks{Youhui Ye and Liang Shi contributed equally to this work.}\hspace{0.7em}
Liang Shi$^{1,2}$\footnotemark[1]\hspace{0.7em}
Lanxin Xiang$^{2}$\hspace{0.7em}
Xueying Liu$^{3}$\hspace{0.7em}
Feng Guo$^{1,2}$\thanks{Corresponding author.}\\[0.4em]
$^{1}$Virginia Tech Transportation Institute\\[0.2em]
$^{2}$Department of Statistics, Virginia Tech\hspace{0.2em}
$^{3}$Department of Statistics, Baylor University\\[0.2em]
{\tt\small feng.guo@vt.edu}
}

\begin{document}
\maketitle

\begin{abstract}
Large-scale datasets often contain many redundant or noisy samples, making training data selection important.
We propose Task-aware Selection with Kernels (TASK), a scalable framework that selects training cases using kernel similarities.
TASK learns selection weights through a kernel-based objective that balances sample representativeness and diversity across the candidate pool.
To improve the scalability, TASK builds a low-rank kernel approximation from a small set of landmark cases, yielding linear time complexity under a fixed landmark budget.
The learned weights guide stochastic sampling of a training subset.
Experiments across diverse downstream tasks and data modalities show that TASK consistently ranks in the top two on most metrics at various budgets, improves coverage of rare and underrepresented classes, and scales to candidate pools of more than \(10^{8}\) samples while reducing selection time by orders of magnitude. The TASK Python package and source code are provided in the supplementary material and will be publicly released with the camera-ready version.
\end{abstract}

\section{Introduction}

Increasing dataset size does not necessarily lead to proportional improvements in model performance~\cite{sorscher2022beyond,gadre2023datacomp}. Large-scale datasets often contain substantial redundancy, noise, and uninformative samples~\cite{abbas2023semdedup}. Effective training data selection has become an increasingly important priority in AI model development~\cite{albalak2024survey,nvidia2025cosmos,baniodeh2025scaling,karpathy2025patent,haussmann2020scalable}. Despite existing efforts in training data selection, systematic approaches that jointly prioritize task relevance, diversity, and the representation of rare but informative samples remain limited.

Existing studies have shown that selecting informative and representative training samples can reduce training costs while preserving model performance. One line of work uses relationships among samples to guide selection. Greedy \(k\)-center aims to cover the feature space, FreeSel compares local semantic patterns from pretrained models, and KTCS uses kernel similarities to promote dispersion \cite{gonzalez1985clustering,xie2023towards,qian2026test}. Another line of work considers how much each sample can contribute to learning. D2 Pruning combines sample difficulty with diversity, while InfoMax balances individual importance against redundancy among selected samples \cite{maharana2024d2,tan2025data}. Despite these advances, balancing task relevance, sample diversity, and computational efficiency remains challenging. Individual scores alone can overlook redundancy, while evaluating similarities across all candidate pairs becomes costly as the pool grows. These limitations motivate a scalable framework that uses task-relevant similarities to account for redundancy across the candidate pool.

To address these limitations, we propose \textbf{TASK} (\textbf{T}ask-\textbf{A}ware \textbf{S}election with \textbf{K}ernels), a scalable framework for selecting informative and diverse training subsets. TASK identifies representative and diverse landmark cases using features extracted from a downstream task model, ensuring that sample similarities capture task-relevant characteristics. Based on these landmarks, TASK jointly estimates a selection weight for each sample across the entire data pool. This process accounts for redundancy among similar samples while maintaining linear time complexity. The resulting weights define a sampling distribution that prioritizes task-relevant and complementary cases, enabling efficient and scalable subset selection from large-scale datasets. The main contributions of TASK are threefold:
(1) A generalizable subset selection framework applicable across diverse data modalities and downstream tasks.
(2) A diversity-aware selection strategy that reduces redundancy while improving the representation of rare and underrepresented cases.
(3) A computationally efficient approach that achieves linear time complexity, $\mathcal{O}(N)$, enabling scalable selection from large datasets.

Experiments across diverse downstream tasks and data modalities demonstrate the effectiveness and generalizability of TASK. The results show that using only 1\%, 5\% and 10\% of the training data, TASK achieves, on average across all tasks, 73.5\%, 87.4\% and 91.7\% of the performance obtained from full-dataset training, respectively. Across different selection budgets, TASK consistently achieves competitive performance against state-of-the-art subset selection methods, with particularly strong results on both overall and rare-case metrics. Notably, on Cityscapes semantic segmentation, TASK improves minority-class IoU by 28.8\% over the best competing method. Scalability simulations further demonstrate that TASK is the only evaluated method capable of handling datasets exceeding $10^8$ samples, reducing selection time by orders of magnitude compared to competing approaches.




\section{Related Work}

\subsection{Training Data Subset Selection}
Training data subset selection aims to reduce the training cost while retaining information useful for downstream learning. Geometric approaches assess representativeness and coverage in a feature space, while importance-based approaches use information produced by model training to guide selection. 

Geometry-based methods use distances or similarities to select representative or diverse examples. \(k\)-means minimizes the total squared distance to cluster centers, with \(k\)-means++ providing a distance-based initialization~\cite{arthur2007kmeanspp}. Facility location maximizes the total similarity of candidates to their closest selected representatives~\cite{wei2015submodularity}, while \(k\)-center minimizes the largest distance from a candidate to the selected set~\cite{gonzalez1985clustering}. Core-set active learning applies \(k\)-center to embeddings from a task model~\cite{sener2018active}, whereas FreeSel uses distances between local semantic patterns from a pretrained model~\cite{xie2023towards}.

Score-based methods assign each example a score that reflects its estimated importance or difficulty. GraNd and EL2N use early gradient norms and prediction errors, respectively~\cite{paul2021deep}, while forgetting scores count how often a previously correct prediction becomes incorrect during training~\cite{toneva2018empirical}. Scores can also come from feature geometry: \citet{sorscher2022beyond} use distances to cluster centroids in self-supervised embeddings to identify examples of moderate difficulty.

Hybrid methods use individual scores and relationships between examples. D2 Pruning uses graph message passing to balance difficulty and diversity~\cite{maharana2024d2}, while InfoMax uses a quadratic objective that rewards individual importance and penalizes pairwise redundancy~\cite{tan2025data}.

\subsection{Kernel-Based Selection}

Kernels provide one way to quantify these relationships by measuring pairwise similarity in a feature space. The selection objective determines how those similarities are used. Kernel herding and kernel thinning select points that preserve information about a distribution, allowing a smaller set to be used to estimate expectations~\cite{chen2012super,dwivedi2024kernel}. Determinantal point processes use kernel submatrix determinants to favor diverse subsets~\cite{kulesza2012determinantal}.

Kernel Test Case Sampling (KTCS) selects a diverse and representative subset for automated-driving safety evaluation~\cite{qian2026test}. However, KTCS scales poorly to large pools because of its $O(N^2)$ time complexity and does not consider task-model representations or training-set selection. TASK addresses this computational bottleneck by using accelerated randomly pivoted Cholesky to construct a low-rank approximation from selected kernel columns~\cite{chen2025randomly,epperly2025embrace}. This allows TASK to optimize the weighted similarity objective over the full candidate pool without forming the full kernel matrix.

\section{Method}

\begin{figure*}[t]
  \centering
  \includegraphics[width=\textwidth]{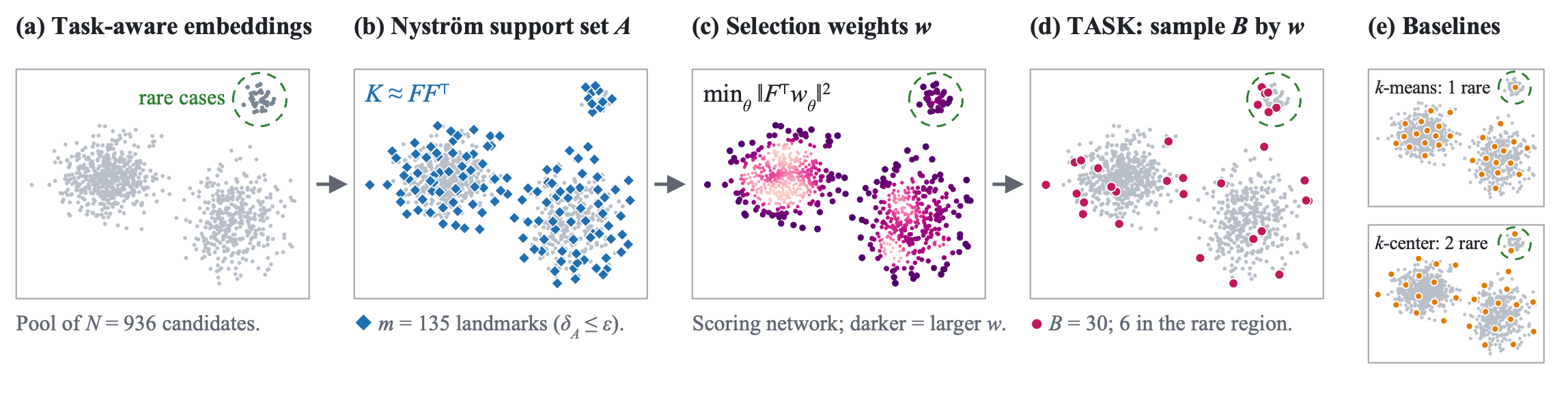}
  \caption{\textbf{Overview of TASK on a 2D toy pool.}
    (a) Each candidate is embedded with a task-aware representation $z_i$; the pool is dominated by two common modes, and rare cases (dashed ring) form a small cluster.
    (b) Randomly pivoted Cholesky adds landmarks (\textcolor[HTML]{1F6FB2}{$\blacklozenge$}) until the reconstruction residual $\delta_A$ falls below $\varepsilon$, giving $\widetilde K = FF^{\top}$ without forming the full kernel.
    (c) A scoring network learns weights $w_\theta$ on the simplex by minimizing $\|F^{\top}w_\theta\|_2^2$; darker points receive larger weight, which shifts toward under-covered regions, including the rare cluster.
    (d) Stochastic sampling by $w$ yields a budget-$B$ subset covering both modes and the rare cluster.
    (e) With the same budget, $k$-means concentrates on the dense cores and $k$-center on extreme boundary points, each selecting at most two rare cases.}
  \label{fig:method}
\end{figure*}

The proposed TASK framework selects training cases through task-specific representations and a kernel-based selection objective. We first represent each case as a feature vector that captures information relevant to the downstream task. A kernel function is used to measure the similarity between each pair of feature vectors. These similarities form a full kernel matrix \(K\). The selection objective uses \(K\) to spread weight across distinct cases while accounting for redundancy in the pool. To avoid computing and storing the full matrix, we select a smaller set of landmark cases and use their similarities to the pool to construct an approximation \(\widetilde{K}\). This approximation is used to learn a selection weight for each candidate. The weights then guide stochastic sampling of the final training subset, which yields better downstream task performance. Figure~\ref{fig:method} illustrates each stage on a toy pool.

\subsection{Kernel-Based Selection Objective}

Let \(\mathcal X=\{x_i\}_{i=1}^{N}\) denote the full training set. For each downstream task, we obtain a representation \(z_i\in\mathbb R^d\) for every candidate case. These representations are constructed from model predictions, confidence scores, intermediate embeddings, or a combination of these outputs. The task-specific construction is described in Section~\ref{sec:exp}.

Selecting diverse cases requires comparing their representations. A pairwise similarity measure allows the selection objective to account for relationships across the candidate pool. We use a Gaussian kernel to express similarity between representations:
\[
k(z_i,z_j)=\exp\left(-\gamma\|z_i-z_j\|_2^2\right),
\]
where \(\|\cdot\|_2\) denotes the Euclidean norm and \(\gamma>0\) controls the distance scale. Larger values of \(\gamma\) make similarity decrease more rapidly with distance. The resulting similarities form the kernel matrix \(K\in\mathbb R^{N\times N}\), with \(K_{ij}=k(z_i,z_j)\).

To encourage dispersion among cases, the selection objective maximizes weighted variance in the kernel feature space. Let \(\mathcal H\) denote the reproducing kernel Hilbert space associated with \(k\), and let \(\phi(z_i)\) denote the corresponding feature, satisfying \(\langle\phi(z_i),\phi(z_j)\rangle_{\mathcal H}=k(z_i,z_j)\). For nonnegative weights \(w=(w_1,\ldots,w_N)^\top\) with \(\sum_i w_i=1\), define the weighted mean \(\mu_w=\sum_i w_i\phi(z_i)\). 
Since the Gaussian kernel has unit diagonal and $\|\mu_w\|_{\mathcal{H}}^2 = w^\top K w$, the weighted variance satisfies (see, e.g.,~\cite{shawe2004kernel})
\begin{equation*}
  \sum_{i=1}^{N} w_i \,\|\phi(z_i)-\mu_w\|_{\mathcal{H}}^2 \;=\; 1 - w^\top K w .
\end{equation*}
Maximizing this variance is therefore equivalent to minimizing $w^\top K w$, a weighted form of the information potential~\cite{principe2010information}.

A multi-layer perceptron with parameters \(\theta\) produces nonnegative, normalized weights \(w_\theta=(w_{\theta,1},\ldots,w_{\theta,N})^\top\). The network is trained using the selection objective
\begin{equation}\label{eq:obj}
\begin{aligned}
& \min_\theta\mathcal L_K(\theta)=w_\theta^\top K w_\theta, \\
& \text{s.t.}\quad w_{\theta,i}\geq0,\; \sum_{i=1}^{N}w_{\theta,i}=1.
\end{aligned}
\end{equation}
The weights define a distribution over the candidate pool. For two independent indices \(I,J\) drawn from this distribution, \(\mathcal L_K(\theta)=\mathbb E[k(z_I,z_J)].\)
The objective therefore measures the expected similarity between two cases drawn according to the learned weights. 
Since \(k(z_i,z_i)=1\), the objective function can be expanded as
\[
\mathcal L_K(\theta)
=\sum_{i=1}^{N}w_{\theta,i}^{2}
+2\sum_{i<j}w_{\theta,i}w_{\theta,j}k(z_i,z_j).
\]
The first term discourages concentrating weight on a few cases. The second penalizes assigning large weights to similar cases. Together, they favor spreading weight across distinct cases.

For \(N\) candidates with \(d\)-dimensional representations, constructing the full kernel matrix \(K\) requires \(O(N^2d)\) operations and \(O(N^2)\) storage. Even after \(K\) is available, each evaluation of the selection objective still requires \(O(N^2)\) operations. To reduce these costs, we approximate \(K\) using similarities between a small set of landmark cases and the full candidate pool.

\subsection{Kernel Support-Set Construction}

To reduce the computational burden, we select a small set of support cases, called landmarks, and compute their kernel similarities to every case in the pool. These similarities are used to approximate the full kernel matrix without computing the similarities between every pair of candidates.

For a set of landmark indices \(A\), the Nystr\"om approximation~\cite{williams2000nystrom} is
\[
\widetilde K_A=K_{:,A}K_{A,A}^{\dagger}K_{A,:},
\]
where \({}^{\dagger}\) denotes the Moore--Penrose pseudoinverse. Here, \(K_{:,A}\) contains the similarities between all candidates and the landmarks, and \(K_{A,A}\) contains the similarities among the landmarks.

We use randomly pivoted Cholesky (RPCholesky) to select the landmarks sequentially \cite{chen2025randomly}. Let \(A_t\) be the first \(t\) landmark indices and let \(F_t\) be the current factor, so that \(\widetilde K_{A_t}=F_tF_t^\top\). The procedure starts with no landmarks and an empty factor. For the Gaussian kernel, the residual scores are
\[
r_i^{(t)}=(K-\widetilde K_{A_t})_{ii} =1-\|(F_t)_{i,:}\|_2^2.
\]
Initially, all scores are one. At each step, the next landmark \(s\) is sampled with probability proportional to \(r_s^{(t)}\), so the first landmark is sampled uniformly.

After selecting \(s\), the procedure computes the kernel column \(K_{:,s}\) and subtracts the part already represented by \(F_t\). The remaining part gives the next column \(f\) of the factor:
\[
f=\frac{K_{:,s}-F_t(F_t)_{s,:}^{\top}}{\sqrt{r_s^{(t)}}}, \qquad F_{t+1}=[F_t,\ f].
\]
The landmark index \(s\) is added to \(A_t\), and each residual score is updated as \(r_i^{(t+1)}=r_i^{(t)}-f_i^2\). Thus, the factor and the residual scores are updated using a kernel column at a time, without forming \(K\) or the full residual matrix. 

To accelerate the sequential selection process, we implement the accelerated RPCholesky \cite{epperly2025embrace}, which groups kernel evaluations and uses rejection sampling to select pivots. The procedure stops when the largest residual score satisfies
\begin{equation}\label{eq:eps}
\delta_A=\max_{1\leq i\leq N}(R_A)_{ii}\leq\varepsilon, \quad R_A=K-\widetilde K_A,
\end{equation}
where \(\varepsilon>0\) is the reconstruction tolerance. At termination, \(m=|A|\) is the number of landmarks and the returned factor \(F\in\mathbb R^{N\times m}\) represents the approximation as \(\widetilde K_A=FF^\top\). In experiments, \(m = 2000\) suffices for \(\varepsilon \leq 0.2\) even when \(N=10^8\).

The residual measures how well the support set represents each candidate in the kernel feature space. Let \(V_A=\operatorname{span}\{\phi(z_j):j\in A\}\) be the feature subspace defined by the support cases, and let \(P_A\) denote orthogonal projection onto this subspace. The induced kernel \(\widetilde K_A\) records similarities between the projected features \(P_A\phi(z_i)\). Each residual diagonal entry is the squared reconstruction error of the corresponding case \cite{chen2025randomly}:
\[
(R_A)_{ii}
=\|\phi(z_i)-P_A\phi(z_i)\|_{\mathcal H}^{2}
=1-\|F_{i,:}\|_2^2.
\]
These errors can be computed directly from \(F\), without forming the full kernel matrix. Support cases are added until the largest residual \(\delta_A=\max_i(R_A)_{ii}\) is at most the tolerance \(\varepsilon\). At termination, every candidate satisfies
\[
\|\phi(z_i)-P_A\phi(z_i)\|_{\mathcal H}^{2}\leq\delta_A\leq\varepsilon,
\qquad i=1,\ldots,N.
\]
The stopping criterion therefore controls reconstruction error for each candidate, rather than only the average error over the pool.

\subsection{Optimization and Subset Sampling}

With the approximated kernel matrix \(\widetilde{K}\), we update the objective function and select the training subset based on it. The information potential in \eqref{eq:obj} is replaced by:
\begin{equation}\label{eq:obj2}
\mathcal{L}_{\widetilde{K}}(\theta)
=w_\theta^\top\widetilde K_Aw_\theta
=\|F^\top w_\theta\|_2^2.
\end{equation}
The multi-layer perceptron \(w_{\theta}\) is optimized  to minimize \(\mathcal{L}_{\widetilde{K}}(\theta)\). The following proposition shows that the same tolerance \(\varepsilon\) bounds the difference between the full and approximate objectives for every feasible weight vector.

\begin{proposition} \label{prop:objective_error}
Let \(A\) satisfy the stopping criterion in \eqref{eq:eps}. For every \(\theta\) with \(w_{\theta,i}\geq 0\) and \(\sum_{i=1}^{N}w_{\theta,i}=1\),
\[
0\leq\mathcal L_K(\theta)-\mathcal L_{\widetilde K}(\theta) =w_\theta^\top R_Aw_\theta \leq\delta_A\leq\varepsilon.
\]
\end{proposition}
Proposition~\ref{prop:objective_error} justifies optimizing the landmark-based objective in place of the full-kernel objective. If the scoring network reaches an approximate objective value within \(\eta\) of its minimum, the resulting weights achieve a full-kernel objective value within \(\eta+\varepsilon\) of the best value attainable by the same network. Thus, the stopping tolerance controls how much objective quality can be lost by using landmarks, apart from the error of the optimizer itself. The proof is provided in the supplementary material.

However, deterministic top-\(B\) selection is not optimal as it ignores the remaining \(N-B\) samples, which might collectively carry a substantial weight.  We instead use Pareto-order sampling \cite{rosen1997sampling} to draw exactly \(B\) distinct cases, favoring cases with larger weights while allowing groups of lower-weight cases to be represented.

Pareto-order sampling selects exactly \(B\) cases without replacement. Independent random variables \(U_i\sim\operatorname{Uniform}(0,1)\) are drawn for all candidates, and the ranking scores are
\[
Q_i=\frac{U_i}{1-U_i}\frac{1-w_i}{w_i}.
\]
The indices of the \(B\) smallest ranking scores form the final training subset \(S\).

\begin{algorithm}[t]
\caption{Task-aware Selection with Kernels (TASK)}
\label{alg:task}
\begin{algorithmic}[1]
\REQUIRE Representations \(\{z_i\}_{i=1}^{N}\), budget \(B\), Gaussian kernel \(k\)
\ENSURE Selected indices \(S\)
\STATE Define kernel entries \(K_{ij}=k(z_i,z_j)\), evaluated as needed
\STATE Construct support indices \(A\) and factor \(F\) using accelerated RPCholesky until \(m=2000\)
\STATE Represent the induced kernel as \(\widetilde K_A=FF^\top\)
\STATE Optimize the scoring network with weights satisfying \(w_{\theta,i}\geq0\) and \(\sum_{i=1}^{N}w_{\theta,i}=1\):
\[
\theta^*=\arg\min_\theta\mathcal L_{\widetilde K}(\theta),
\qquad
\mathcal L_{\widetilde K}(\theta)=\|F^\top w_\theta\|_2^2
\]
\STATE Set \(w_i\leftarrow w_{\theta^*,i}\) for all \(i\)
\STATE Draw independent \(U_i\sim\operatorname{Uniform}(0,1)\) for all \(i\)
\STATE Compute \(Q_i\leftarrow\dfrac{U_i}{1-U_i}\dfrac{1-w_i}{w_i}\) for all \(i\)
\STATE Let \(S\) contain the indices of the \(B\) smallest \(Q_i\)
\STATE \textbf{return} \(S\)
\end{algorithmic}
\end{algorithm}

\begin{table*}[t]
\centering
\caption{Downstream performance at three selection budgets.
The two highest means for each metric and budget are in bold,
including ties. The SHRP2 dataset setup follows \cite{shi2022realtime},
with 1,820 crashes, 6,848 near-crashes, and 59,997 normal
driving segments. Cityscapes Rare-2 IoU averages IoU for
train and bus, which occur in 4.8\% and 9.2\% of training
images, respectively. BDD100K detection uses mAP@50:95.}
\label{tab:main_results}
\footnotesize
\setlength{\tabcolsep}{2pt}
\begin{tabular*}{\textwidth}{@{\extracolsep{\fill}}ll*{8}{c}@{}}
\toprule
\multirow{3}{*}{Budget}
  & \multirow{3}{*}{Method}
  & \multicolumn{2}{c}{SHRP2}
  & \multicolumn{2}{c}{Cityscapes}
  & \multicolumn{4}{c}{BDD100K} \\
& & \multicolumn{2}{c}{Classification}
  & \multicolumn{2}{c}{Segmentation}
  & \multicolumn{2}{c}{2D detection}
  & \multicolumn{2}{c}{Lane marking} \\
\cmidrule(lr){3-4}\cmidrule(lr){5-6}
\cmidrule(lr){7-8}\cmidrule(lr){9-10}
  & & Macro F1 & Rare-2 F1 & mIoU & Rare-2 IoU
       & mAP & Rare-4 AP & mF & Rare-2 F \\
\midrule
1\% & Uniform & 0.5523\std{0.0802} & 0.3433\std{0.1137}
& 0.4157\std{0.0069} & 0.0134\std{0.0145}
& 0.1638\std{0.0044} & 0.1159\std{0.0097}
& 0.4303\std{0.0027} & 0.3907\std{0.0127} \\
& \(k\)-means & 0.7418\std{0.0378} & 0.6220\std{0.0566}
& 0.4085\std{0.0126} & 0.0199\std{0.0168}
& 0.1713\std{0.0024} & 0.1299\std{0.0038}
& 0.4296\std{0.0078} & 0.3862\std{0.0419} \\
& \(k\)-center & 0.7387\std{0.0190} & 0.6234\std{0.0269}
& \textbf{0.4409}\std{0.0019} & 0.0893\std{0.0309}
& 0.1846\std{0.0015} & 0.1597\std{0.0014}
& 0.4363\std{0.0017} & 0.4133\std{0.0149} \\
& FreeSel & 0.7559\std{0.0437} & 0.6425\std{0.0663}
& 0.4230\std{0.0085} & 0.0288\std{0.0358}
& 0.1663\std{0.0053} & 0.1199\std{0.0092}
& 0.4268\std{0.0085} & 0.3775\std{0.0328} \\
& KTCS & \textbf{0.7893}\std{0.0278} & \textbf{0.6934}\std{0.0416}
& 0.4380\std{0.0133} & \textbf{0.1100}\std{0.0788}
& \textbf{0.1850}\std{0.0036} & \textbf{0.1604}\std{0.0096}
& 0.4316\std{0.0036} & 0.3980\std{0.0160} \\
& InfoMax & 0.6944\std{0.0258} & 0.5663\std{0.0369}
& 0.3989\std{0.0080} & 0.0035\std{0.0033}
& 0.1825\std{0.0031} & 0.1573\std{0.0047}
& 0.4234\std{0.0049} & 0.3779\std{0.0277} \\
& D2 Pruning & 0.3108\std{0.0000} & 0.0000\std{0.0000}
& 0.3986\std{0.0134} & 0.0003\std{0.0004}
& 0.1593\std{0.0042} & 0.1061\std{0.0098}
& \textbf{0.4386}\std{0.0008} & \textbf{0.4214}\std{0.0064} \\
\midrule
& TASK & \textbf{0.8133}\std{0.0221} & \textbf{0.7295}\std{0.0325}
& \textbf{0.4422}\std{0.0052} & \textbf{0.1417}\std{0.0437}
& \textbf{0.1879}\std{0.0031} & \textbf{0.1670}\std{0.0078}
& \textbf{0.4382}\std{0.0062} & \textbf{0.4235}\std{0.0330} \\
\midrule
5\% & Uniform & 0.7798\std{0.0625} & 0.6767\std{0.0936}
& 0.5170\std{0.0072} & 0.1887\std{0.0297}
& 0.2142\std{0.0008} & 0.1774\std{0.0022}
& 0.5204\std{0.0012} & 0.5865\std{0.0054} \\
& \(k\)-means & \textbf{0.8673}\std{0.0057} & \textbf{0.8074}\std{0.0084}
& 0.5173\std{0.0056} & 0.2482\std{0.0170}
& 0.2288\std{0.0010} & 0.2069\std{0.0021}
& \textbf{0.5213}\std{0.0009} & 0.5904\std{0.0009} \\
& \(k\)-center & 0.8663\std{0.0069} & 0.8058\std{0.0103}
& \textbf{0.5555}\std{0.0010} & \textbf{0.3886}\std{0.0171}
& \textbf{0.2420}\std{0.0022} & 0.2360\std{0.0037}
& 0.5196\std{0.0071} & 0.5937\std{0.0160} \\
& FreeSel & 0.8628\std{0.0072} & 0.8008\std{0.0106}
& 0.5202\std{0.0088} & 0.2308\std{0.0711}
& 0.2158\std{0.0034} & 0.1808\std{0.0066}
& 0.5174\std{0.0019} & 0.5748\std{0.0101} \\
& KTCS & 0.8582\std{0.0094} & 0.7945\std{0.0135}
& 0.5452\std{0.0038} & 0.3542\std{0.0251}
& 0.2404\std{0.0011} & 0.2308\std{0.0025}
& 0.5204\std{0.0003} & \textbf{0.5948}\std{0.0067} \\
& InfoMax & 0.8648\std{0.0066} & 0.8037\std{0.0097}
& 0.5208\std{0.0082} & 0.1910\std{0.0867}
& 0.2405\std{0.0003} & \textbf{0.2370}\std{0.0009}
& 0.4970\std{0.0041} & 0.5460\std{0.0157} \\
& D2 Pruning & 0.5755\std{0.0062} & 0.3779\std{0.0091}
& 0.5014\std{0.0072} & 0.0999\std{0.0549}
& 0.2007\std{0.0028} & 0.1499\std{0.0065}
& 0.5208\std{0.0025} & 0.5878\std{0.0071} \\
\midrule
& TASK & \textbf{0.8706}\std{0.0097} & \textbf{0.8123}\std{0.0143}
& \textbf{0.5555}\std{0.0019} & \textbf{0.3914}\std{0.0235}
& \textbf{0.2423}\std{0.0006} & \textbf{0.2396}\std{0.0001}
& \textbf{0.5215}\std{0.0024} & \textbf{0.6051}\std{0.0102} \\
\midrule
10\% & Uniform & 0.8503\std{0.0093} & 0.7819\std{0.0138}
& 0.5683\std{0.0100} & 0.3789\std{0.0471}
& 0.2378\std{0.0011} & 0.2098\std{0.0026}
& 0.5428\std{0.0022} & 0.6229\std{0.0112} \\
& \(k\)-means & 0.8812\std{0.0046} & 0.8278\std{0.0068}
& 0.5770\std{0.0092} & 0.4173\std{0.0386}
& 0.2552\std{0.0003} & 0.2448\std{0.0015}
& \textbf{0.5483}\std{0.0062} & 0.6294\std{0.0096} \\
& \(k\)-center & \textbf{0.8833}\std{0.0051} & \textbf{0.8306}\std{0.0076}
& \textbf{0.6005}\std{0.0095} & \textbf{0.4936}\std{0.0397}
& \textbf{0.2621}\std{0.0020} & \textbf{0.2594}\std{0.0057}
& 0.5444\std{0.0025} & 0.6308\std{0.0042} \\
& FreeSel & 0.8758\std{0.0048} & 0.8198\std{0.0071}
& 0.5717\std{0.0103} & 0.3528\std{0.0959}
& 0.2394\std{0.0020} & 0.2116\std{0.0055}
& 0.5413\std{0.0010} & 0.6194\std{0.0058} \\
& KTCS & 0.8715\std{0.0070} & 0.8131\std{0.0105}
& 0.5868\std{0.0050} & 0.4724\std{0.0296}
& 0.2598\std{0.0014} & 0.2532\std{0.0034}
& 0.5455\std{0.0012} & \textbf{0.6355}\std{0.0068} \\
& InfoMax & \textbf{0.8822}\std{0.0061} & 0.8290\std{0.0090}
& 0.5805\std{0.0107} & 0.3760\std{0.0441}
& 0.2585\std{0.0022} & 0.2550\std{0.0043}
& 0.5333\std{0.0069} & 0.6064\std{0.0077} \\
& D2 Pruning & 0.8670\std{0.0057} & 0.8067\std{0.0085}
& 0.5735\std{0.0066} & 0.4052\std{0.0490}
& 0.2419\std{0.0007} & 0.2183\std{0.0004}
& 0.5452\std{0.0011} & 0.6305\std{0.0049} \\
\midrule
& TASK & 0.8821\std{0.0073} & \textbf{0.8291}\std{0.0108}
& \textbf{0.5950}\std{0.0029} & \textbf{0.4997}\std{0.0414}
& \textbf{0.2605}\std{0.0014} & \textbf{0.2570}\std{0.0043}
& \textbf{0.5461}\std{0.0061} & \textbf{0.6331}\std{0.0026} \\
\midrule
100\% & --- & 0.8905\std{0.0042} & 0.8411\std{0.0062}
&0.6531\std{0.0010}  & 0.5898\std{0.0052}
& 0.3010\std{0.0004} & 0.2916\std{0.0011}
& 0.6051\std{0.0068} & 0.6900\std{0.0067} \\
\bottomrule
\end{tabular*}
\end{table*}

\section{Experiments}\label{sec:exp}

The experiments evaluate TASK in terms of downstream performance, rare-class coverage, scalability, and robustness to design choices.
Following the experimental setup (Sec.~4.1), TASK is compared with seven baselines across four tasks (Sec.~4.2), followed by analyses of rare-class coverage (Sec.~4.3), scalability to pools of up to $10^8$ samples (Sec.~4.4), and ablation and sensitivity studies (Sec.~4.5).

\subsection{Experimental Setup}\label{sec:exp_setup}

\paragraph{Datasets and tasks.}
TASK is evaluated on three datasets across four downstream tasks: kinematics classification on SHRP2~\cite{hankey2016shrp2},  semantic segmentation on Cityscapes~\cite{cordts2016cityscapes}, and 2D object detection and lane-marking detection on BDD100K~\cite{yu2020bdd100k}. These tasks cover both visual and vehicle-motion data, with different prediction targets and output structures. Each dataset is divided into separate training, validation, and test sets. Cases are selected only from the full training set. The validation set is used for model selection and hyperparameter tuning, while the test set is reserved for final evaluation. 

\paragraph{Case representation.}
Each case is represented by a compact feature vector tailored to the downstream task. For SHRP2, functional principal component analysis is applied separately to the acceleration time series.  For Cityscapes semantic segmentation, the representation describes scene composition through the fraction of image pixels assigned to each semantic class, reduced to 16 dimensions by principal component analysis (PCA). For BDD100K, the representations combine class-level prediction summaries with eight shared visual features obtained by applying PCA to intermediate YOLOv8s features. The 2D detection representation summarizes predicted object counts and confidence by class, while the lane-marking representation summarizes predicted pixel counts and confidence by lane class.

\paragraph{Selection and training protocol.}
For each task, an initial model is trained on a randomly sampled set of \(B_0\) cases (less than 1\%). Its outputs are used to construct representations for the remaining candidate pool. Each selection method then chooses \(B\) additional cases. A downstream model is trained on the combined set of \(B_0+B\) cases and evaluated on the fixed evaluation split. Methods share the same initial cases, model initialization, and training settings within each run. All selection methods use the same case representations \(z_i\). The only exception is FreeSel~\cite{xie2023towards}, which is defined on patch-level features from a pretrained DINO model~\cite{caron2021emerging}.

\paragraph{Evaluation metrics.}
For SHRP2 classification, we report Macro F1 and the mean F1 over two rare classes (Rare-2 F1). For Cityscapes semantic segmentation, we report mean intersection over union (mIoU) and the mean IoU for train and bus (Rare-2 IoU). For BDD100K object detection, we report mAP@50:95 and the mean AP over rider, bus, motorcycle, and bicycle (Rare-4 AP). For BDD100K lane marking, we report the mean F-score (mF) and the mean F-score over two rare lane classes (Rare-2 F). We average the results over 100 runs for SHRP2 and 10 runs for each of the other tasks.

\paragraph{Implementation details.}
For SHRP2 classification, a CNN--LSTM takes the three-axis acceleration time series as input. 
We use SegFormer-B0~\cite{xie2021segformer} for Cityscapes semantic segmentation, YOLOv8s~\cite{jocher2023yolov8} for BDD100K object detection, and SegFormer-B1 for BDD100K lane marking. 

TASK uses a Gaussian kernel with \(\gamma=B^{4/d}\), where \(B\) is the selection budget and \(d\) is the representation dimension. The reconstruction tolerance is \(\varepsilon=0.2\). Across all experiments, fewer than 2,000 support cases are needed to meet this tolerance. The scoring network is a two-layer multi-layer perceptron trained for 200 steps with Adam at a learning rate of \(5\times10^{-4}\). SHRP2 clssification runs on  4 V100 16G GPUs, other downstream tasks run on two NVIDIA A100 80G GPUs.

\subsection{Task and Performance}

This subsection evaluates whether the subsets selected by TASK yield better downstream models than those selected by SOTA methods. Table~\ref{tab:main_results} compares downstream performance on four tasks at three selection budgets. At the 1\% budget, TASK achieves the best overall and rare-case performance on every task, except for overall lane-marking performance, where it ranks second by a narrow margin. In particular, TASK exceeds the second-best method by 5.2\% in Rare-2 F1 on SHRP2 and by 28.8\% in Rare-2 IoU on Cityscapes. Across the 1\%, 5\%, and 10\% budgets, TASK ranks within the top two on every rare-case metric. Compared with full-dataset training, TASK achieves on average 73.5\%, 87.4\%, and 91.7\% of the overall performance across the four tasks while using only 1\%, 5\%, and 10\% of the training data, respectively. Overall, these results indicate that TASK selects compact training subsets that preserve overall performance while improving the coverage of rare cases, with the largest gains under the tightest budget.

\subsection{Rare-Class Coverage in Selected Training Data}

In this subsection, we examine what each method adds to the training subset. On BDD100K, we use ground-truth annotations to compare the composition of the selections at matched budgets.

\begin{table}[t]
\centering
\caption{Rare-class composition of the selected subsets for BDD100K object detection. Rare images contain at least one annotated rider, bus, motorcycle, or bicycle. Large-box percentage is among rare boxes. Bold: best method per metric and budget.}
\label{tab:training_coverage}
\footnotesize
\setlength{\tabcolsep}{2pt}
\resizebox{\columnwidth}{!}{%
\begin{tabular}{@{}l*{9}{r}@{}}
\toprule
\multirow{2}{*}{Method}
& \multicolumn{3}{c}{Rare images (\%)}
& \multicolumn{3}{c}{Rare boxes}
& \multicolumn{3}{c}{Large rare boxes (\%)} \\
\cmidrule(lr){2-4}\cmidrule(lr){5-7}\cmidrule(lr){8-10}
  & 1\% & 5\% & 10\% & 1\% & 5\% & 10\% & 1\% & 5\% & 10\% \\
\midrule
\textit{Pool} & 20.3 & 20.3 & 20.3 & -- & -- & -- & 28.4 & 28.4 & 28.4 \\
\midrule
Uniform       & 17.5 & 20.3 & 20.6 & 72  & 1,111 & 2,510 & 29.4 & 29.0 & 28.6 \\
\(k\)-means  & 28.7 & 31.5 & 35.9 & 111 & 2,183 & 5,512 & 31.6 & 30.5 & 31.8 \\
\(k\)-center & 73.3 & 59.8 & 52.7 & 509 & 4,809 & 8,381 & 39.3 & 34.3 & 33.2 \\
FreeSel      & 21.7 & 21.8 & 21.6 & 88  & 1,176 & 2,555 & 33.8 & 31.4 & 30.7 \\
KTCS         & 72.3 & 59.7 & 50.2 & 505 & 4,907 & 8,061 & 38.1 & 36.2 & 35.4 \\
InfoMax      & 71.0 & 57.1 & 48.1 & 443 & 4,703 & 7,613 & \textbf{47.6} & 33.9 & 33.5 \\
D2 Pruning   & 12.5 & 15.3 & 22.0 & 44  & 755   & 2,859 & 16.5 & 24.1 & 30.2 \\
\midrule
TASK & \textbf{79.8} & \textbf{65.2} & \textbf{54.1}
     & \textbf{642} & \textbf{5,498} & \textbf{8,625}
     & 39.2 & \textbf{36.6} & \textbf{36.4} \\
\bottomrule
\end{tabular}%
}
\end{table}

TASK selects the highest share of images containing rare classes and the largest number of rare boxes at all three budgets (Table~\ref{tab:training_coverage}). The difference is largest at the 1\% budget: 79.8\% of the images added by TASK contain a rare class, compared with 73.3\% for \(k\)-center and 17.5\% for Uniform. TASK also adds 642 rare boxes at this budget, compared with 509 for \(k\)-center and 72 for Uniform. These results are consistent with the higher Rare-4 AP at the smallest budget (Table~\ref{tab:main_results}). 
Large boxes account for 36.4--39.2\% of its rare objects, compared with 28.4\% in the candidate pool. These instances occupy more pixels and may provide clearer visual cues for learning rare classes when training data is limited.



\begin{figure*}[t]
  \centering
  \includegraphics[width=\textwidth]{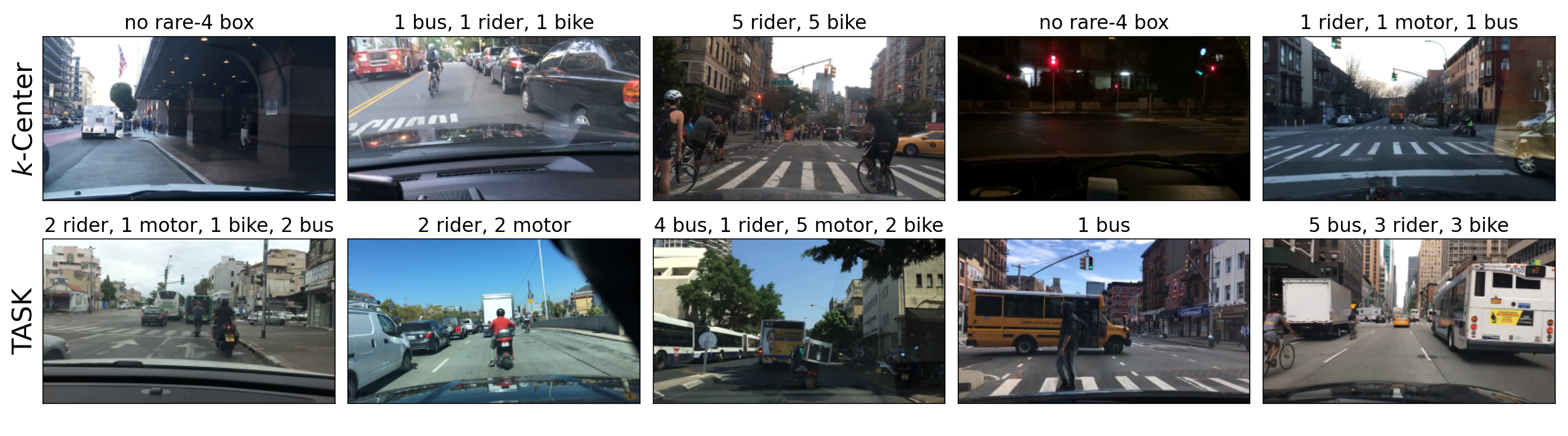}
  \caption{Selections on BDD100K at the 1\% budget. Top: first five \(k\)-center picks. Bottom: five highest-weight TASK picks. Labels: ground-truth counts of rider, bus, motorcycle, and bicycle.}
  \label{fig:gallery_kcenter_task}
\end{figure*}

At the 1\% budget, both \(k\)-center and TASK select images with rare objects, but a scene can be unusual without containing examples of the rare classes. For instance, one of the \(k\)-center images in Figure~\ref{fig:gallery_kcenter_task} shows a dark road with no annotations from the four rare classes. In contrast, every TASK image contains at least one rare object, and some contain objects from several rare classes.

\subsection{Scalability}\label{sec:scalability}

\begin{table}[t]
  \centering
  \scriptsize
  \setlength{\tabcolsep}{2pt}
  \caption{\textbf{Time complexity of subset-selection methods.}
    $N$: pool size; $B$: budget; $d$: embedding dimension; $m$: Nystr\"om landmarks;
    $T$: optimization steps; $h$: weight-network width; $k$: graph neighbors; $C$: SSP clusters;
    $I$, $R$: $k$-means iterations and restarts;
    ``$B$-indep.'': cost does not grow with $B$; ``At $B{=}\rho N$'': growth in $N$ for a fixed fraction $\rho\in(0,1)$.}
  \label{tab:complexity}
  
  \medmuskip=0.5mu \thickmuskip=1mu 
  \resizebox{\columnwidth}{!}{%
  \begin{tabular}{@{}l@{\hspace{3pt}}l@{\hspace{3pt}}c@{\hspace{3pt}}c@{}}
    \toprule
    Method & Time complexity & $B$-indep. & At $B{=}\rho N$ \\
    \midrule
    $k$-means ($K{=}B$)                   & $O(NBdIR)$                                               & \ding{55} & $O(N^2)$ \\
    $k$-center        & $O(NBd)$                                                 & \ding{55} & $O(N^2)$ \\
    FreeSel$^\dagger$ & $O(NBd)$                                               & \ding{55} & $O(N^2)$ \\
    D2 Pruning      & \begin{tabular}[t]{@{}l@{}}$O(N^2 d) + O(Nk)$\\ $\;+\,O(NB)$\end{tabular}                               & \ding{55} & $O(N^2)$ \\
    InfoMax         & \begin{tabular}[t]{@{}l@{}}$O(NCdIR) + O(N^2 d)$\\ $\;+\,O(TNk)$\end{tabular}                           & \ding{51} & $O(N^2)$ \\
    KTCS              & $O(N^2 d + TN^2)$                                        & \ding{51} & $O(N^2)$ \\
    \midrule
    TASK (ours)        & \begin{tabular}[t]{@{}l@{}}$O(Nmd + Nm^2$\\ $\;+\,TN(m + dh)) + O(m^3)$\end{tabular}                    & \ding{51} & $\mathbf{O(N)}$ \\
    \bottomrule
  \end{tabular}}
\end{table}

To demonstrate the practical scalability of TASK to large-scale datasets, scalability is evaluated through theoretical time complexity analysis and empirical selection time on data pools of up to $10^8$ samples. As shown in Table~\ref{tab:complexity}, TASK is the only evaluated method with linear time complexity, $O(N)$, when the selection budget is a fixed fraction of the data pool (e.g., 1\%, 5\%, or 10\%), consistent with the experimental settings.

To evaluate scalability with respect to pool size, synthetic pools are constructed to mimic the real data distribution of SHRP2 classification task (rare-event time-series classification), characterized by a small proportion of rare-event windows among predominantly normal windows. Starting from the original labeled training pool, synthetic pools of sizes $N \in \{5\times10^4, 2\times10^5, 10^6, 5\times10^6, 2\times10^7, 10^8\}$ are generated by sampling real windows with replacement and adding Gaussian noise with a standard deviation equal to 5\% of each feature dimension's range. Each synthetic window retains its source label, approximately preserving the original data structure and class imbalance. All methods are evaluated using a fixed selection budget of 1\% ($B=0.01N$) and a fixed random seed. Each method--pool size configuration is executed in an independent process on a single NVIDIA V100 GPU (16 GB); all methods run on the GPU. 
Wall-clock selection time is recorded. The empirical scaling exponent of each method is estimated as the slope of $\log(\text{time})$ versus $\log N$, using the two largest successfully completed pool sizes. Each method is evaluated on progressively larger pools until the available device memory is exceeded or the two-hour execution limit is reached.

\begin{figure}[t]
  \centering
  \includegraphics[width=0.85\columnwidth]{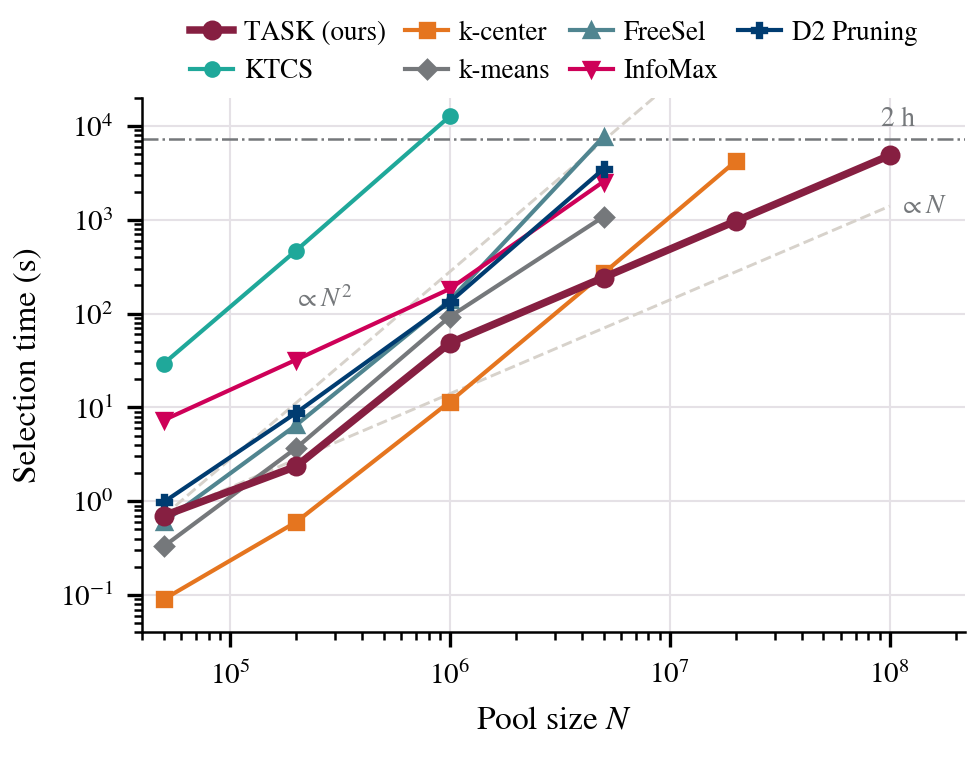}
  \caption{Selection time vs.\ pool size $N$ at a 1\% budget (log--log). Dashed grey lines: $\propto N$ and $\propto N^2$ slopes; dash-dotted line: two-hour limit. Curves end at the largest pool each method completed.}
  \label{fig:scalability}
\end{figure}

Figure~\ref{fig:scalability} shows the measured selection time. The curve of TASK runs parallel to the $O(N)$ reference, whereas the curves of all other methods run parallel to the $O(N^2)$ reference, matching the complexities in Table~\ref{tab:complexity}. At small pool sizes, $k$-center is the fastest method, but TASK overtakes it at about $N{=}5\times10^6$; at $N{=}2\times10^7$, TASK is $4.3\times$ faster than $k$-center. Apart from $k$-center, no baseline completes a pool of $2\times10^7$ windows within two hours, and TASK is the only method that selects from a pool of $10^8$ windows within the limit.

\subsection{Ablation Studies and Sensitivity Analysis}

The ablation study evaluates the impact of the Nystr\"om kernel approximation on selection quality and computational efficiency by comparing TASK with and without approximation across varying numbers of landmarks $m$. It compares RPCholesky with uniformly random landmark selection. Sensitivity to the Gaussian kernel bandwidth $\gamma$ is also examined, along with a proposed budget- and dimension-aware selection rule. All other components are held fixed in each analysis.

\paragraph{Landmark sensitivity.}

To achieve linear time complexity $O(N)$, TASK employs a Nystr\"om approximation of the kernel matrix with a fixed number of landmarks. To evaluate the impact of this approximation on selection quality and downstream performance, the simulation setup in section~\ref{sec:scalability} is adopted with a fixed pool size of $N=1.2\times10^5$, the largest size at which TASK without approximation fits within the available memory. The non-approximated TASK serves as the reference. Across 100 random seeds, TASK is evaluated with $m \in \{100, 500, 1000, 2000, 8000, 20000\}$ landmarks and a fixed selection budget of 1\%. Selection overlap with the non-approximated reference and wall-clock selection time are recorded. The rare-event time-series classifier described in section~\ref{sec:exp_setup} is subsequently trained on each selected subset to assess the impact of approximation on downstream test performance.


\begin{table}[t]
  \centering
  \footnotesize
  \setlength{\tabcolsep}{4pt}
  \caption{Landmark sensitivity on a simulated pool of $N{=}1.2{\times}10^{5}$ windows
    (budget 1\%, 100 seeds, one V100). \emph{Overlap}: share of selected windows also selected
    without approximation. \emph{Macro F1} / \emph{Min.\ F1}: test Macro F1 over all classes / the two
    minority classes. Values are means $\pm$ 95\% CI over seeds.}
  \label{tab:landmark_sensitivity}
  \begin{tabular}{@{}lcccc@{}}
    \toprule
    Landmarks & Overlap (\%) & Time (s) & Macro F1 & Min.\ F1 \\
    \midrule
    $m{=}100$    & 89.2\,$\pm$\,1.6 & 1.4   & 0.823\,$\pm$\,0.003 & 0.743\,$\pm$\,0.004 \\
    $m{=}500$    & 90.4\,$\pm$\,1.6 & 1.4   & \textbf{0.826\,$\pm$\,0.003} & \textbf{0.747\,$\pm$\,0.004} \\
    $m{=}1000$   & 90.6\,$\pm$\,1.6 & 1.4   & \textbf{0.826\,$\pm$\,0.003} & \textbf{0.747\,$\pm$\,0.004} \\
    $m{=}2000$ & 91.5\,$\pm$\,1.5 & 1.6 & 0.825\,$\pm$\,0.003 & 0.746\,$\pm$\,0.004 \\
    $m{=}8000$   & 94.0\,$\pm$\,1.3 & 28.2  & 0.822\,$\pm$\,0.003 & 0.742\,$\pm$\,0.004 \\
    $m{=}20000$  & 97.0\,$\pm$\,1.0 & 99.1  & 0.823\,$\pm$\,0.003 & 0.743\,$\pm$\,0.004 \\
    \midrule
    No approx.  & 100              & 168.7 & 0.823\,$\pm$\,0.003 & 0.743\,$\pm$\,0.004 \\
    \bottomrule
  \end{tabular}
\end{table}

As shown in Table~\ref{tab:landmark_sensitivity}, TASK achieves over 90\% selection overlap with the non-approximated version using only 500 landmarks, while reducing selection time by approximately two orders of magnitude (1.4 s vs. 168.7 s). Increasing the number of landmarks further improves selection overlap at the cost of increased computation time. Despite differences in selected samples, downstream classification performance remains nearly identical across all configurations in terms of both overall Macro-F1 and minority-class F1. Notably, $m=500$ and $m=1000$ achieve slightly higher F1 scores than the non-approximated version. Thus, landmark approximation greatly improves efficiency while preserving selection quality and downstream performance.

\paragraph{Landmark selection strategy.}
RPCholesky is evaluated against uniform random landmark selection on the $10^8$-window pool from Sec.~\ref{sec:scalability}, using $m=2000$ landmarks across 30 random seeds. A window is considered unrepresented if its reconstruction residual exceeds 0.5. Compared with uniform sampling, RPCholesky reduces the fraction of unrepresented windows from 3.9\% to 2.3\% overall, with more substantial reductions for the rare crash (40.7\% to 28.3\%) and near-crash (16.5\% to 8.6\%) classes. These improvements are consistent across all 30 seeds. RPCholesky also eliminates landmark redundancy, achieving a numerical rank of 2000 compared with 1898 for uniform sampling, while increasing selection time by only approximately 8\%. Thus, RPCholesky builds a more representative support set, particularly for rare classes.

\begin{table}[t]
\centering
\caption{Overlap (\%) between the subset selected at the default bandwidth
\(\gamma_0=B^{4/d}\) and the subsets selected at bandwidths from
\(0.5\gamma_0\) to \(2\gamma_0\). Synthetic data: three Gaussian clusters
(47.5\%, 47.5\%, 5\%), \(d=20\), \(B=0.01N\), fixed seeds.}
\label{tab:gamma_sens}
\footnotesize
\setlength{\tabcolsep}{3pt}
\begin{tabular}{@{}rcccccc@{}}
\toprule
\multirow{2}{*}{\(N\)} & \multicolumn{6}{c}{Subset overlap (\%)} \\
\cmidrule(lr){2-7}
& \(0.5\gamma_0\) & \(0.75\gamma_0\) & \(\gamma_0\)
      & \(1.25\gamma_0\) & \(1.5\gamma_0\) & \(2\gamma_0\) \\
\midrule
 5,000 & 90.0 & 96.0 & 100.0 & 98.0 & 96.0 & 90.0 \\
10,000 & 94.0 & 99.0 & 100.0 & 95.0 & 93.0 & 89.0 \\
20,000 & 88.5 & 95.5 & 100.0 & 96.5 & 83.5 & 89.0 \\
50,000 & 88.8 & 94.8 & 100.0 & 92.0 & 90.0 & 87.2 \\
\bottomrule
\end{tabular}
\end{table}

\paragraph{Robustness of kernel bandwidth.}
Choosing the bandwidth of a Gaussian kernel has no generally accepted solution: the widely used median heuristic has little theoretical justification~\cite{garreau2017median}, and work on kernel-based point selection notes that a universal bandwidth rule is still missing~\cite{chen2021mmdflow} or leaves kernel choice out of scope~\cite{chen2025stationary}.
After min--max scaling the features to \([0,1]^d\), we set \(\gamma_0=B^{4/d}\). There are two reasons for the choice:
First, as the selection budget \(B\) grows, a larger \(\gamma_0\) makes similarity decay over shorter distances, helping distinguish nearby cases. At a fixed budget, \(\gamma_0\) decreases with \(d\) to offset the tendency for squared distances to grow with dimension.
Second, the selected subsets remain largely stable across the tested kernel settings. Across all pool sizes and five alternative values from \(0.5\gamma_0\) to \(2\gamma_0\), the selected subsets share 83.5--99.0\% of their selected samples with the default subset.
For the two settings closest to the default, \(0.75\gamma_0\) and \(1.25\gamma_0\), the overlap is 92.0--99.0\% (Table~\ref{tab:gamma_sens}).



\section{Conclusion}

We propose TASK, a scalable framework for task-aware training data selection that prioritizes informative and diverse samples while reducing redundancy. By leveraging downstream model representations and a landmark-based kernel approximation, TASK achieves linear time complexity, $O(N)$. Experiments across diverse tasks and data modalities demonstrate strong overall and rare-case performance, particularly under limited selection budgets. Scalability simulations further demonstrate that TASK can efficiently handle datasets exceeding $10^8$ samples, substantially outperforming competing methods in computational efficiency.

\section*{LLM Usage Statement}
The authors used Claude (Anthropic) and ChatGPT (OpenAI) to edit and refine author-written text and bibliography entries throughout the paper, and to assist with experiment, plotting, and data-processing scripts. Claude generated parts of the implementation code, which the authors reviewed and tested. No LLM was used for the research ideas, claims, or conclusions.

{
    \small
    \bibliographystyle{ieeenat_fullname}
    \bibliography{main}
}

\clearpage
\setcounter{page}{1}
\maketitlesupplementary

\appendix

\section{Proof of Proposition 1}
\label{sec:objective_error_proof}

\noindent\textbf{Proposition~\ref{prop:objective_error}.}
\textit{Let \(A\) be the support set, and let \(R_A=K-\widetilde K_A\) be the residual of the support-induced kernel. Suppose the stopping criterion in \eqref{eq:eps} is satisfied:
\(\delta_A=\max_{1\le i\le N}(R_A)_{ii}\le\varepsilon\).
Then for every feasible weight vector \(w_\theta\), with \(w_{\theta,i}\ge 0\) and \(\sum_{i=1}^{N}w_{\theta,i}=1\),}
\[
0\le \mathcal L_K(\theta)-\mathcal L_{\widetilde K}(\theta) = w_\theta^\top R_Aw_\theta \le \delta_A\le\varepsilon.
\]

\noindent\textit{Proof.}
Let \(P_A\) be the orthogonal projection onto the span of the landmark features in \(\mathcal H\). For each candidate, write \(e_i=\phi(z_i)-P_A\phi(z_i)\). The projected features are orthogonal to the residual features, so \((R_A)_{ij}=\langle e_i,e_j\rangle_{\mathcal H}\). In particular, \(\|e_i\|_{\mathcal H}^{2}=(R_A)_{ii}\le\delta_A\) for every \(i\).

By the definitions of the two objectives, their difference is \(w_\theta^\top R_Aw_\theta\). Using the residual Gram representation and the triangle inequality gives
\[
\begin{aligned}
w_\theta^\top R_Aw_\theta
&=\left\|\sum_{i=1}^{N} w_{\theta,i} e_i\right\|_{\mathcal H}^{2}\\
&\le \left(\sum_{i=1}^{N} w_{\theta,i}\|e_i\|_{\mathcal H}\right)^2\\
&\le \delta_A\left(\sum_{i=1}^{N} w_{\theta,i}\right)^2 =\delta_A.
\end{aligned}
\]
The squared norm also gives the lower bound. The stopping criterion \(\delta_A\le\varepsilon\) completes the proof. \hfill\(\square\)

\section{Implementation Details}
\label{sec:supp_bdd_impl}

This section describes the task-aware representations and the downstream training of each task. The TASK Python package and the source code to reproduce these baselines are included in the supplementary material (\texttt{TASK\_code.zip}).

\subsection{Task-Aware Representations}

\paragraph{SHRP2 classification (\(d=15\)).}
We apply functional principal component analysis (FPCA) separately to the acceleration time series along each of the three axes. The first five component scores from each axis form the 15-dimensional representation used for subset selection.

\paragraph{Cityscapes semantic segmentation (\(d=16\)).}
We represent scene composition by the fraction of image pixels assigned to each semantic class. We apply principal component analysis (PCA) to these class proportions and retain the first 16 components for subset selection.

\paragraph{BDD100K 2D object detection (\(d=28\)).}
We summarize the stage-1 YOLOv8s predictions by their maximum confidence and log-transformed box count for each of the ten object classes. We append eight principal component scores from intermediate features of a COCO-pretrained YOLOv8s.

\paragraph{BDD100K lane marking (\(d=24\)).}
We summarize the stage-1 SegFormer-B1 predictions by their maximum softmax probability and log-transformed pixel count for each of the eight lane classes. We append the same eight YOLOv8s principal component scores used for object detection.

\paragraph{BDD100K lane marking (\(d=24\)).}
We apply the stage-1 SegFormer-B1 to every candidate image and use its output at one-quarter resolution. Coordinates 1--8 record the maximum softmax probability for each of the eight lane classes across the image. Coordinates 9--16 record \(\log(1+p_c)\), where \(p_c\) is the number of pixels predicted as class \(c\). Coordinates 17--24 are the same eight YOLOv8s principal component scores used for object detection.

\subsection{Downstream Training and Evaluation}

Within each task, all selection methods use the same downstream model and training recipe. We average subset results over 100 runs for SHRP2 and 10 runs for each of the other tasks.

\paragraph{SHRP2 classification.}
A CNN--LSTM takes the three-axis acceleration time series directly as input. The FPCA scores are used only for subset selection. We report macro F1 and the mean F1 across the two rare classes (Rare-2 F1).

\paragraph{Cityscapes semantic segmentation.}
We train SegFormer-B0 on the selected images. We report mean intersection over union (mIoU) across semantic classes and the mean IoU for train and bus (Rare-2 IoU).

\paragraph{BDD100K evaluation protocol.}
For both BDD100K tasks, each run follows the same recipe; only the training list and random seed change. We evaluate the final weights on the \(10{,}000\) BDD100K validation images without selecting a checkpoint based on validation performance.

\paragraph{BDD100K 2D object detection.}
We initialize YOLOv8s with COCO-pretrained weights and train for 50 epochs with SGD, an initial learning rate of \(0.01\), and batch size 16. We report mAP@50:95 and the mean AP@50:95 for rider, bus, motorcycle, and bicycle (Rare-4 AP).

\paragraph{BDD100K lane marking.}
We initialize SegFormer-B1 with Cityscapes-pretrained weights and train for 50 epochs with AdamW, a base learning rate of \(6\times10^{-5}\), and batch size 16. We report the mean F-score across all eight lane classes (mF) and across double white and single yellow (Rare-2 F), using a two-pixel matching tolerance at \(640\times360\).

\paragraph{BDD100K full-data reference.}
The BDD100K 100\% results in Table~\ref{tab:main_results} use all \(70{,}000\) training images with the same task-specific recipe and are averaged over three seeds.

\subsection{Baseline Settings}

For each task and selection budget, all methods select from the same candidate pool. To isolate the effect of the selection rule, all baselines except FreeSel use the same case representations \(z_i\) as TASK. FreeSel retains its own feature extraction procedure and uses patch-level features from a DINO ViT-S/16 on the same pool. After selection, all subsets are used to train the same downstream model under the same task-specific training recipe.

D2 Pruning runs in self-supervised mode with unit difficulty scores for all candidates, \(k=25\), and \(\gamma_r=0\). InfoMax runs in unsupervised mode and uses SSP with cosine similarities between \(k\)-nearest neighbors. KTCS uses the exact \(N\times N\) kernel matrix and sets \(\gamma\) to the median pairwise distance in the candidate pool. KTCS uses Pareto sampling to select the final subset from the learned weights.

\begin{table}[h]
\centering
\small
\setlength{\tabcolsep}{3pt}
\caption{Rare-class coverage on Cityscapes. We report the percentage of selected images containing a train or bus and the total number of train and bus instances (mean and standard deviation over 10 seeds). \textit{Pool} gives the expected values under uniform sampling. Bold marks the top two method means per column, including ties.}
\label{tab:supp_cityscapes_rare_coverage}
\resizebox{\columnwidth}{!}{%
\begin{tabular}{lcccccc}
\toprule
 & \multicolumn{3}{c}{Rare images (\%)} & \multicolumn{3}{c}{Rare instances} \\
\cmidrule(lr){2-4}\cmidrule(lr){5-7}
Method & 1\% & 5\% & 10\% & 1\% & 5\% & 10\% \\
\midrule
\textit{Pool} & 13.4 & 13.4 & 13.4 & 5.5 & 27.6 & 55.2 \\
\midrule
Uniform     & 7.8\std{5.1} & 12.7\std{4.1} & 12.9\std{2.5} & 3.7\std{0.6} & 25.7\std{8.5} & 54.0\std{15.0} \\
\(k\)-means  & 6.7\std{0.0} & 11.3\std{2.4} & 12.9\std{2.9} & 2.0\std{0.0} & 25.0\std{6.6} & 52.7\std{9.1} \\
\(k\)-center & 21.1\std{5.1} & \textbf{24.2}\std{1.7} & \textbf{22.7}\std{1.2} & 11.3\std{1.2} & \textbf{56.3}\std{7.4} & \textbf{102.7}\std{8.5} \\
KTCS        & \textbf{26.7}\std{5.8} & 21.3\std{2.7} & 19.2\std{1.7} & \textbf{12.0}\std{3.0} & 48.0\std{8.0} & 85.7\std{5.5} \\
InfoMax     & 14.4\std{5.1} & 15.1\std{4.4} & 15.0\std{2.1} & 5.7\std{1.5} & 28.0\std{7.8} & 59.3\std{11.0} \\
FreeSel     & 8.9\std{5.1} & 15.1\std{2.0} & 14.6\std{0.5} & 3.3\std{2.1} & 39.0\std{1.7} & 68.7\std{2.5} \\
D2 Pruning  & 10.0\std{5.8} & 13.6\std{4.3} & 16.3\std{2.6} & 3.0\std{1.7} & 23.0\std{6.1} & 71.0\std{10.4} \\
\midrule
TASK        & \textbf{27.8}\std{1.9} & \textbf{25.8}\std{1.9} & \textbf{23.2}\std{0.8} & \textbf{12.0}\std{3.6} & \textbf{63.0}\std{7.5} & \textbf{110.3}\std{3.8} \\
\bottomrule
\end{tabular}}
\end{table}

\begin{figure*}[!t]
\centering
\includegraphics[width=0.8\textwidth,height=0.55\textheight,keepaspectratio]{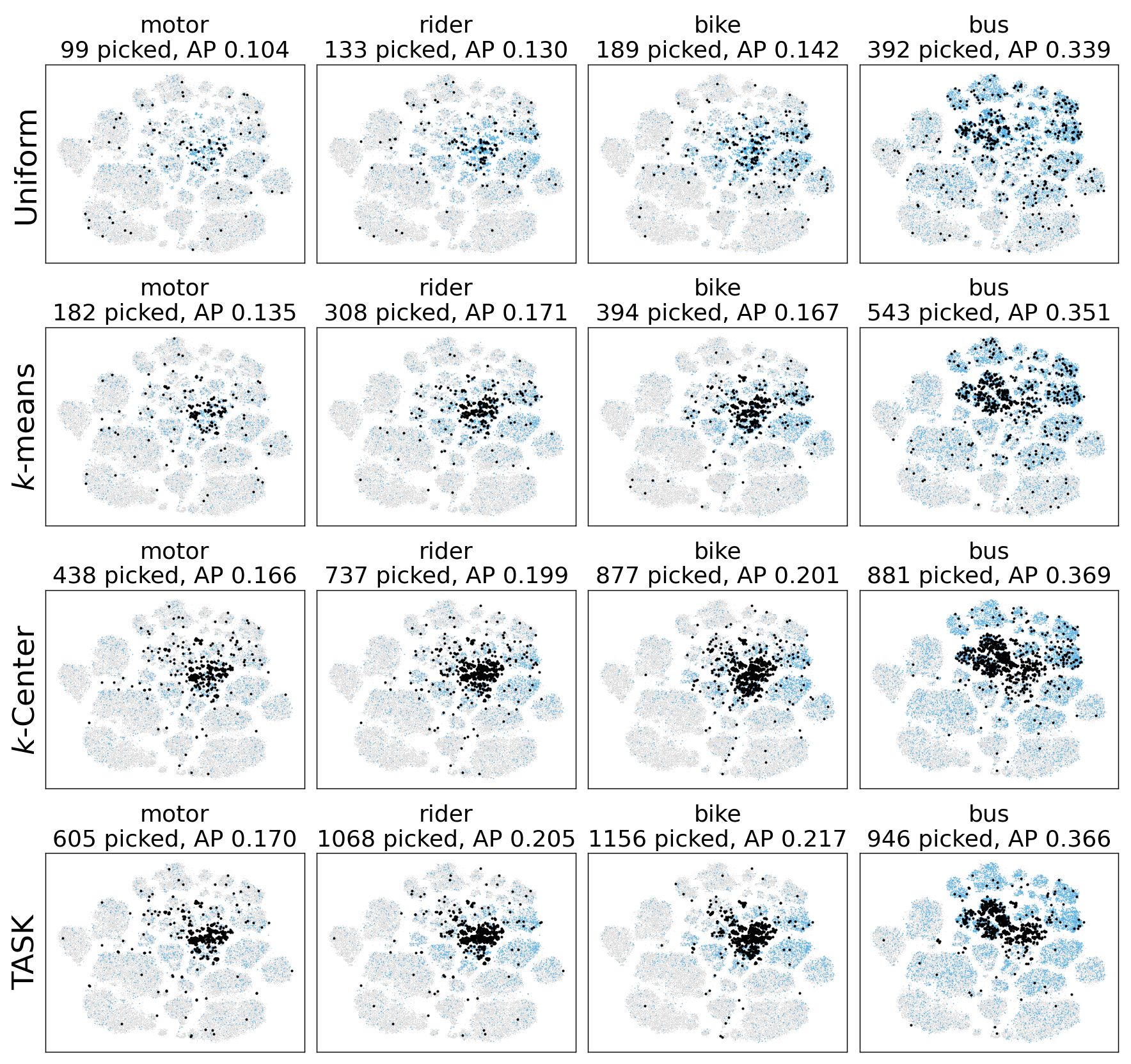}
\caption{Sample selections for BDD100K 2D detection at the 5\% budget (seed 1). Gray points show the full candidate pool, blue points mark images containing the indicated class, and black points mark selected images containing that class. Panel titles report the selected count and per-class AP@50:95.}
\label{fig:supp_tsne}
\end{figure*}

\section{Analysis of Selected Subsets}

\subsection{Rare-Class Coverage on Cityscapes}
\label{sec:supp_bdd_stats}

Table~\ref{tab:supp_cityscapes_rare_coverage} compares how often the selected subsets contain trains and buses. TASK selects the highest share of images containing either class at all three budgets: 27.8\%, 25.8\%, and 23.2\% at the 1\%, 5\%, and 10\% budgets, respectively, compared with 13.4\% in the candidate pool. TASK also selects the most annotated train and bus instances at the 5\% and 10\% budgets and ties with KTCS at 1\%. These results complement the Rare-2 IoU results in Table~\ref{tab:main_results} by showing how many rare-class examples each method provides under the same image budget.

\subsection{Selection Patterns in the BDD100K Representation Space}
\label{sec:supp_tsne}
Figure~\ref{fig:supp_tsne} shows how Uniform, \(k\)-means, \(k\)-center, and TASK select images at the 5\% budget. Each column highlights images containing one rare class on a t-SNE map of the detection representation. These images are scattered across the map but cluster most densely in the central region. This pattern suggests that the task-aware representation captures structure relevant to rare-object detection. Uniform sampling follows the density of the full pool, while \(k\)-means selects more rare-class images than Uniform but fewer than \(k\)-center and TASK.

Under the same image budget, TASK selects more images containing motorcycles (605 vs.\ 438), riders (1{,}068 vs.\ 737), and bicycles (1{,}156 vs.\ 877) than \(k\)-center. TASK also achieves higher per-class AP for all three classes. For buses, TASK selects somewhat more images (946 vs.\ 881), but its AP is slightly lower (0.366 vs.\ 0.369). Thus, TASK increases the number of rare-class training images, with higher detection AP for three of the four classes in this comparison.

\subsection{Qualitative Selection Examples on BDD100K}
\label{sec:supp_gallery}

\begin{figure*}[!t]
\centering
\includegraphics[width=0.9\textwidth,height=0.8\textheight,keepaspectratio]{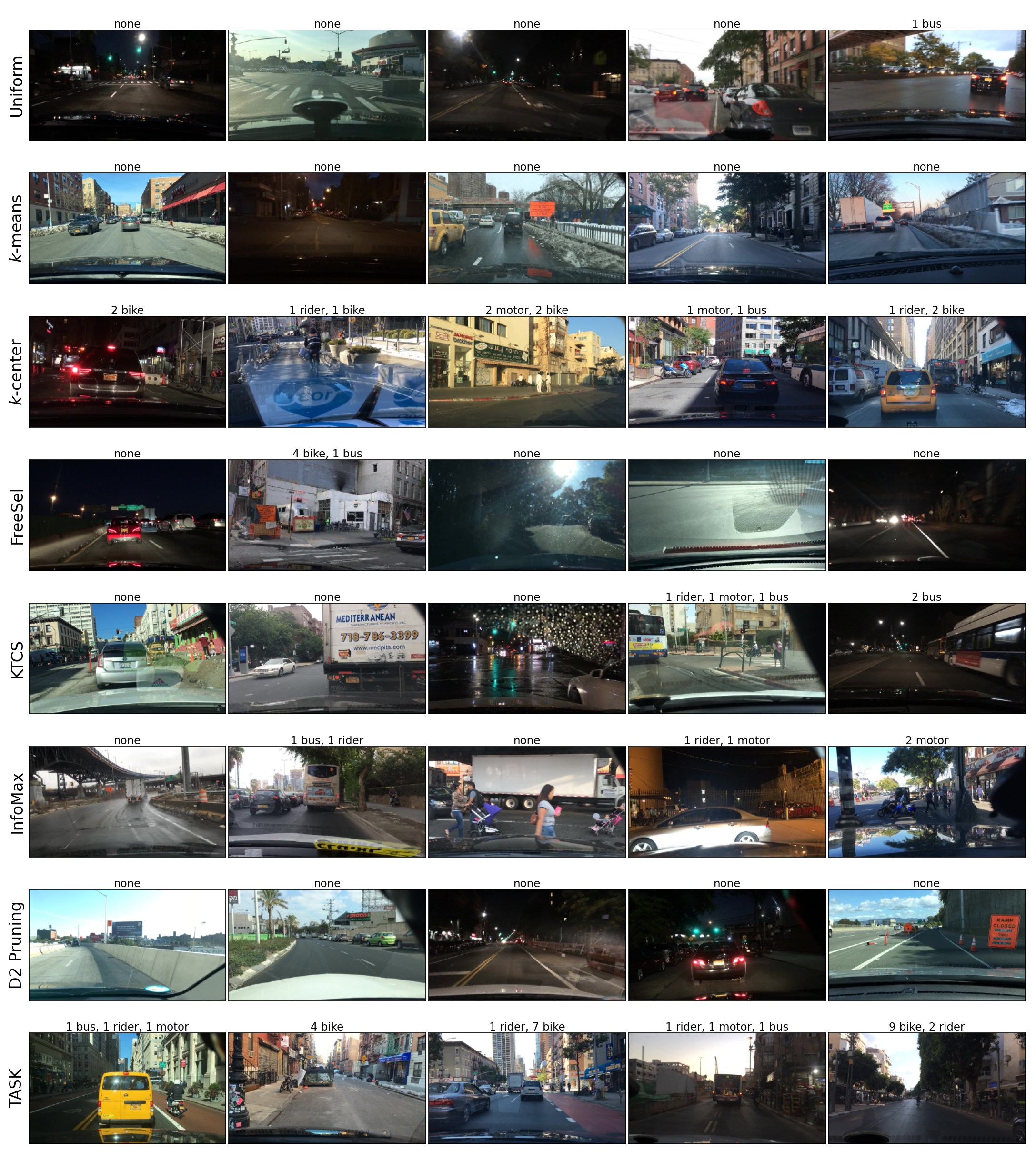}
\caption{Five images drawn uniformly at random from the 200 stage-2 selections of each method, BDD100K 2D detection at the 1\% budget (seed 2). Labels: ground-truth counts of rider, bus, motorcycle and bicycle; ``none'' marks images without these classes.}
\label{fig:supp_gallery}
\end{figure*}

Figure~\ref{fig:gallery_kcenter_task} shows the first images selected by \(k\)-center and the selected images with the highest TASK weights. For a comparison under the same display rule, Figure~\ref{fig:supp_gallery} shows five images drawn uniformly at random from the 200 images selected by each of the eight methods at the 1\% budget. The labels give the annotated counts of riders, buses, motorcycles, and bicycles.

Four or five of the displayed images for Uniform, \(k\)-means, FreeSel, and D2 Pruning contain none of these classes, consistent with their low rare-image shares in Table~\ref{tab:training_coverage}. For KTCS and InfoMax, two or three images contain none, while every displayed \(k\)-center and TASK image contains at least one rare object. At the same budget, the gallery illustrates differences in both the frequency of rare-class images and the number of rare objects per image.

\end{document}